\documentclass{article} 
\usepackage{iclr2027_conference,times}

\usepackage{amsmath,amsfonts,bm}

\def\eqref#1{equation~\ref{#1}}

\def\1{\bm{1}}

\DeclareMathAlphabet{\mathsfit}{\encodingdefault}{\sfdefault}{m}{sl}
\SetMathAlphabet{\mathsfit}{bold}{\encodingdefault}{\sfdefault}{bx}{n}

\usepackage{hyperref}
\usepackage{url}
\usepackage{booktabs}
\usepackage{multirow}
\usepackage{makecell}
\usepackage{pifont}
\usepackage{graphicx}
\usepackage{xcolor}
\usepackage{colortbl}
\usepackage{capt-of}
\usepackage{wrapfig}
\usepackage{microtype}
\title{Look Ahead Together, Act Locally:\\ Learning a Shared Predictive Brain for\\ Multi-Robot Manipulation}

\author{Yu-Yang Sheng$^{1}$, Chang-Hsun Wu$^{1}$, Kuei-Chun Wang$^{1}$, Hung-Kai Chung$^{1}$, \\
\bfseries Sheng-Yu Huang$^{2}$, Chi-Pin Huang$^{2\dagger}$, Yu-Chiang Frank Wang$^{1,2\dagger}$ \\
$^{1}$Graduate Institute of Communication Engineering, National Taiwan University \\
$^{2}$NVIDIA \quad $^{\dagger}$Equal advising \\
{\hypersetup{pdfborder={0 0 0}}\href{https://look-ahead-together.github.io}{\textcolor{magenta}{\texttt{https://look-ahead-together.github.io}}}}
}

\newcommand{\methodtagline}{Look Ahead Together, Act Locally}

\iclrfinalcopy 
\begin{document}

\maketitle

\begin{abstract}

Multi-robot manipulation requires robots to coordinate their actions while reliably performing their individual operations. Existing approaches often face a trade-off between decentralized policies that preserve per-robot controllers but lack global coordination context, and centralized policies that model team interactions but tightly couple coordination with joint action generation. In this paper, we introduce a multi-robot manipulation framework built on the principle of \textit{\methodtagline}. Our method separates coordination from control through a shared predictive \textit{Brain} and individual \textit{Action Experts}. Given all robots' observations and a language instruction, the Brain learns a shared prediction of the collaborative future through alignment with future multi-view 3D features, and derives corresponding guidance for each Action Expert. The frozen Brain then guides independently adapted single-robot policies, enabling coordinated action while preserving their modularity. Experiments on RoboFactory and bimanual tasks in RoboTwin~2.0 demonstrate 86.8\% and 73.5\% average success rates, respectively, consistently outperforming decentralized and centralized baselines while preserving a modular interface that enables individual experts to be replaced without retraining the Brain or other controllers.

\end{abstract}

\section{Introduction}

Recent advances in robot learning have enabled increasingly capable single-robot manipulation policies~\citep{kim2024openvla,team2024octo,black2024pi_0}. Many tasks, however, can benefit from multiple robots acting across a larger workspace, jointly supporting shared objects, or executing independent operations in parallel~\citep{lai2025roboballet,liu2025planning,jiang2023mastering,qin2025robofactory}. For example, positioning a large panel during assembly may require robots to support and control it from different locations~\citep{chen2026robots,wang2016kinematic,nunziante2025assembling}. Realizing these benefits requires more than capable individual manipulation. The robots must also coordinate where and when they act so that their operations remain spatially and temporally compatible~\citep{qin2025robofactory,he2025latent,dong2025mimic,park2026distilling,chen2026robots}. Even when each robot can perform its operation reliably, the team may fail if these operations occur in the wrong order or at incompatible positions~\citep{qin2025robofactory,chen2026robots}.

\begin{figure}[t]
  \centering
  \includegraphics[width=0.9\textwidth]{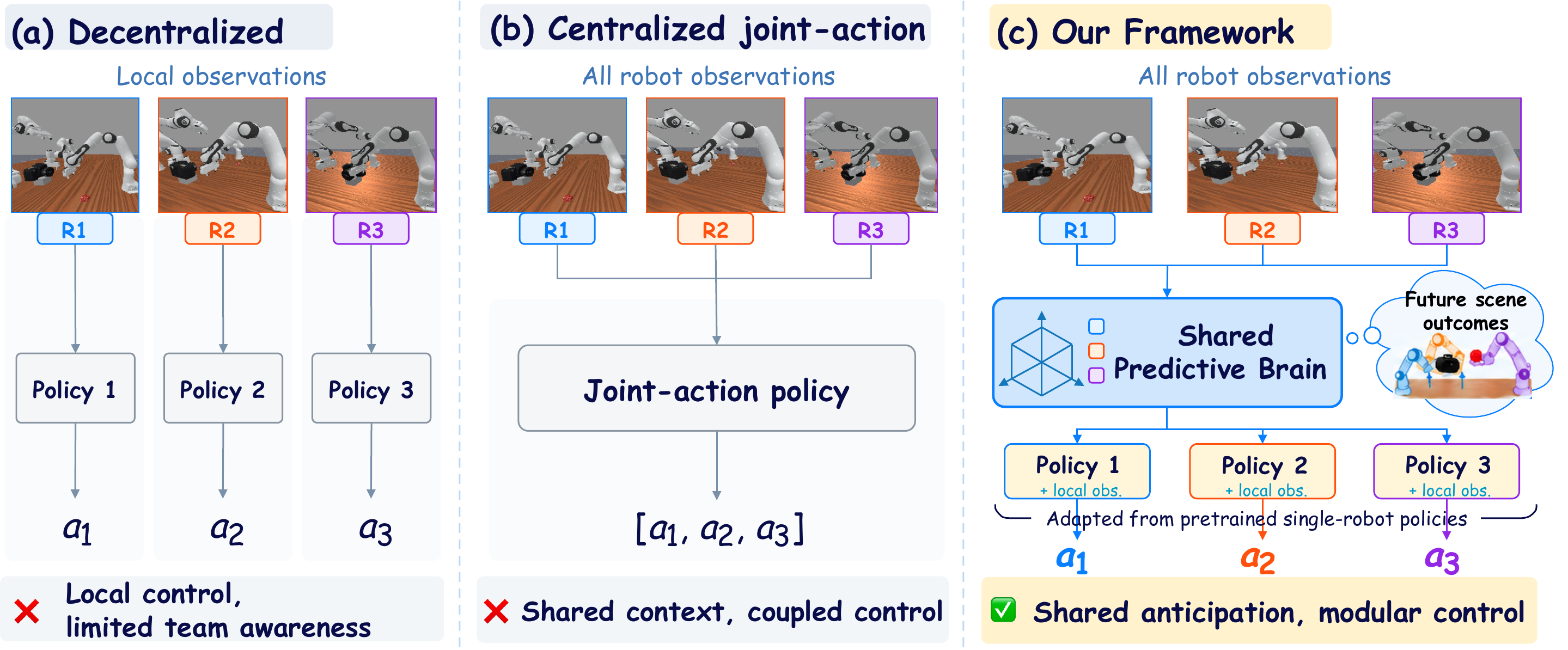}
  \caption{\textbf{Illustration of different coordination paradigms for multi-robot manipulation.} Decentralized policies in (a) retain independent per-robot control but have limited team awareness due to local observations, while centralized joint-action policies in (b) exploit shared observations at the cost of coupled control. Our framework in (c) combines shared anticipation with modular control through a predictive Brain and independently adaptable single-robot policies.}
  \label{fig:teaser}
\end{figure}

A natural way to extend single-robot capabilities to a robot team is to deploy a separate policy for each robot, with each policy using its local observations to predict its own actions. This \emph{decentralized} design (Figure~\ref{fig:teaser}a)  retains a per-robot observation–action interface, making it easier to reuse pretrained single-robot policies and adapt them to different robot roles~\citep{doshi2026chorus}. However, local observations may not reveal a teammate's progress or changes to shared objects, making it difficult for each robot to determine when and how to act~\citep{park2026distilling,chen2026robots}. Concurrent work CLS-DP~\citep{park2026distilling} addresses this challenge by learning a locally inferred coordination latent supervised by future team kinematics. Its inference nevertheless remains decentralized, requiring each robot to infer the team's future behavior from its own partial observations. When relevant teammate states or shared-object changes fall outside this local view, these predictions may not reflect the team's actual progress. A robot may therefore begin its next operation while its teammate is still completing the preceding one.

Aggregating observations across robots can reveal task-relevant information missing from an individual robot's view. Centralized joint-action policies (Figure~\ref{fig:teaser}b) use these shared observations to model dependencies across robot motions~\citep{wang2026gaudp,fu2024mobile}. GauDP~\citep{wang2026gaudp} first reconstructs a shared 3D representation of the current scene from all robots' views, and a single policy then uses this representation to jointly predict the actions of the entire team. However, these joint-action policies couple coordination with individual action generation within a single model, making it less straightforward to retain pretrained single-robot policies as independently adaptable controllers~\citep{im2026twinvla,lu2025anybimanual}. In particular, they do not expose a separate action model for each robot that can be replaced while keeping the other controllers fixed. Moreover, GauDP's reconstruction objective grounds its shared representation in the current scene without explicitly supervising future scene outcomes involving robots and shared objects~\citep{wang2026gaudp}. When two robots carry a panel, for example, anticipating its future position and orientation can guide both robots toward compatible motions. These considerations motivate a shared predictive model that integrates observations across robots to provide robot-specific guidance, while allowing each controller to be adapted independently.

In this paper, we propose a multi-robot manipulation framework built on the principle of \textit{\methodtagline}. A shared predictive Brain anticipates collaborative scene outcomes, while individual action experts generate each robot's actions (Figure~\ref{fig:teaser}c). Given all robots' current RGB observations and the language instruction, the Brain learns solely through future 3D feature alignment. For each robot, we jointly use representations from multiple Brain depths to predict features of its future view extracted by a frozen 3D foundation model~\citep{wang2025vggt}. These targets provide supervision for anticipating scene outcomes involving both robot configurations and changes to shared objects. Future observations and the 3D foundation model are used only during Brain training. We then freeze the Brain and adapt a pretrained single-robot policy for each robot, conditioning its action generation on the corresponding Brain guidance and local observations. This modular design also allows an individual expert to be replaced by adapting a new action model to the same guidance, without retraining the Brain or the other experts.

Our main contributions are summarized as follows.
\begin{itemize}
    \item We introduce a multi-robot manipulation framework that separates centralized multi-view anticipation by a shared predictive Brain from decentralized action generation by individual robot policies.
    \item We develop multi-depth future 3D feature alignment to train the Brain to anticipate collaborative scene outcomes involving both robots and shared objects.
    \item We adapt pretrained single-robot policies to collaborative tasks by training each policy to use predictive guidance from a frozen Brain.
\end{itemize}
\section{Related Work}

\paragraph{Generalist Robot Learning.}
Generalist robot policies such as Octo~\citep{team2024octo}, OpenVLA~\citep{kim2024openvla}, and $\pi_0$~\citep{black2024pi_0} learn transferable manipulation capabilities from demonstrations spanning diverse tasks and robot embodiments. Their pretrained visual representations and action models can be adapted to new tasks and configurations with less task-specific training~\citep{team2024octo}. This transferability makes them a natural foundation for multi-robot systems, where pretrained single-robot policies can be reused as separate controllers for different robots~\citep{doshi2026chorus}. Our method builds on this modularity by retaining independently adaptable single-robot policies while augmenting them with predictive guidance from a shared Brain.

\paragraph{Multi-Robot Collaborative Manipulation.}
Existing multi-robot manipulation policies differ in how coordination information is shared and how robot actions are generated~\citep{qin2025robofactory,doshi2026chorus,park2026distilling,wang2026gaudp, fan2026mawam}. 
\emph{Decentralized} approaches preserve separate per-robot controllers, making individual policies easier to reuse and adapt, but each robot must coordinate from locally available information. CHORUS~\citep{doshi2026chorus} adapts a shared pretrained VLA using per-robot training examples and deploys an independent copy on each robot, conditioned on local observations and a robot-identifying prompt. Concurrent work CLS-DP~\citep{park2026distilling} improves such local coordination by distilling future team kinematics into coordination latents, but each robot still infers these latents from its own observation and the shared instruction. 
In contrast, \emph{centralized} approaches can directly exploit observations across the team, but typically couple coordination with joint action generation. GauDP~\citep{wang2026gaudp}, for example, reconstructs shared 3D Gaussian context from all robots' views and uses the resulting representation to jointly predict actions for the entire team. 
Our method combines global context with modular action generation through a shared predictive Brain that integrates observations from all robots to produce robot-specific predictive guidance, while separate robot experts generate actions and can be adapted independently.

\paragraph{Predictive and Geometric Representations for Robot Control.}
Prior work improves robot control by incorporating predictive supervision or geometric priors into policy representations. For future-aware control, CoT-VLA~\citep{zhao2025cot} and ThinkAct~\citep{huang2026thinkact,huang2026fast} guide action generation with visual subgoals and latent plans, respectively, while WorldVLA~\citep{cen2025worldvla} learns action-conditioned future image prediction. FLARE~\citep{zheng2025flare} instead aligns policy features with embeddings of future observations. Complementary work injects geometric structure into policy representations using 3D models. Spatial Forcing~\citep{li2026spatial} supervises policy features with VGGT~\citep{wang2025vggt} representations, while ROCKET~\citep{sun2026rocket} extends such alignment across multiple network depths. These methods improve a single policy's representation from its own observations, and applying them independently to multiple robots would still require each robot to infer future scene evolution from a partial view. Our method instead trains a shared Brain from all robots' observations using multi-depth future 3D feature alignment, allowing each robot policy to receive predictive guidance for its own view informed by the entire team.
\section{Method}
\label{sec:method}
\begin{figure}[t]
  \centering
  \includegraphics[width=\textwidth]{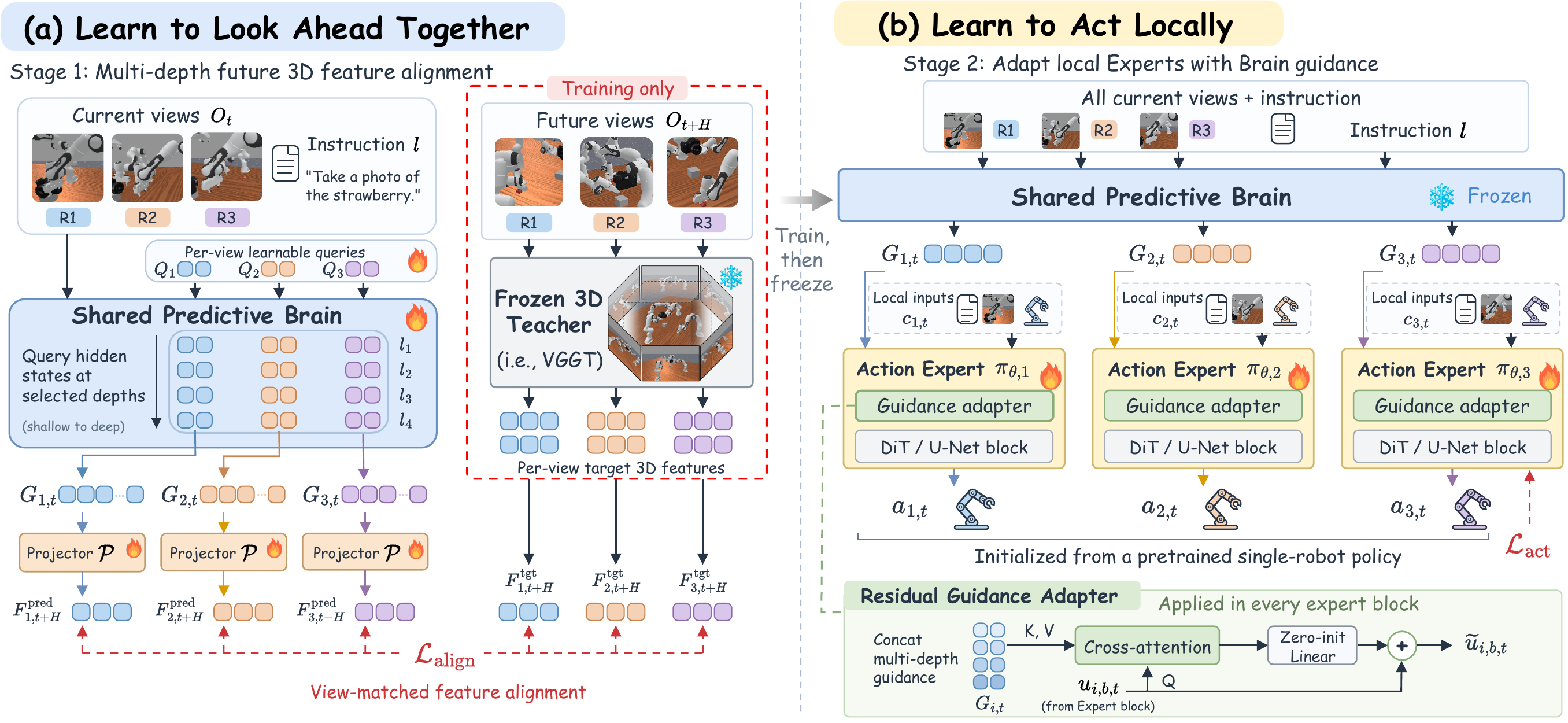}
\caption{
\textbf{Overview of our method.}
\textbf{(a)}
The shared predictive Brain maps all robots' current observations $O_t$ and instruction $l$ to robot-specific guidance $G_{i,t}$, trained by aligning multi-depth hidden representations with future 3D features from a frozen teacher.
\textbf{(b)}
Each Action Expert is initialized from a pretrained single-robot policy and incorporates its Brain guidance through residual adapters, while the Brain remains frozen.
}
  \label{fig:method}
\end{figure}

\subsection{Problem Formulation}
\label{sec:problem_formulation}

Consider $N$ robots operating in a shared workspace under a language instruction $l$. At time $t$, each robot $i \in \{1,\ldots,N\}$ receives an RGB observation $o_{i,t}$ and its proprioceptive state $s_{i,t}$, with $O_t = (o_{1,t},\ldots,o_{N,t})$ denoting the multi-robot RGB observations. Our goal is to generate an action chunk $a_{i,t}$ for each robot so that the robots jointly accomplish the task specified by $l$. We omit within-chunk indices for simplicity. To address this task, we propose a framework comprising a shared predictive Brain and a separate action Expert for each robot (Figure~\ref{fig:method}). The Brain jointly processes all robots' observations $O_t$ and the instruction $l$, producing robot-specific predictive guidance $G_{i,t}$ for each robot. Each Expert combines this guidance with its local observation $o_{i,t}$, proprioceptive state $s_{i,t}$, and the instruction $l$ to generate an action chunk $a_{i,t}$. We train our framework in two stages. In the first stage, we learn the Brain through future 3D feature alignment (Section~\ref{sec:brain}). In the second stage, we initialize each Expert from a pretrained single-robot policy and adapt it to use the frozen Brain guidance (Section~\ref{sec:guidance}). Section~\ref{sec:training_inference} describes the learning strategy and inference procedure.

\subsection{Learning the Brain through Future 3D Feature Alignment}
\label{sec:brain}

To provide predictive guidance for coordinated action, we first train the Brain to anticipate future collaborative scene outcomes. We obtain supervision from a frozen 3D foundation model~\citep{wang2025vggt}, which extracts scene features from future multi-view observations in demonstrations. By predicting these future features from the current observations and language instruction, the Brain learns representations that capture how the collaborative scene is expected to evolve.

\paragraph{Forming Robot-Specific Guidance with Learnable Queries.}
The Brain is a Vision-Language Model (VLM) that jointly processes all robots' current RGB observations $O_t$ and the language instruction $l$. Frozen visual encoders extract patch tokens from each observation view, which are projected into the language model's hidden space and concatenated with the instruction tokens. We then append $N$ sets of learnable query tokens, $Q_1,\ldots,Q_N$, one for each robot, where
\begin{equation}
Q_i = (q_{i,1},\ldots,q_{i,M})
\end{equation}
contains $M$ learnable queries associated with robot $i$. All query tokens attend bidirectionally to one another and to the shared visual and language context, allowing each robot's queries to integrate information across all observation views. The remaining tokens retain the backbone's original causal attention structure. We maintain the same robot ordering across observation views, query sets, and supervision targets, so that $Q_i$ is trained to produce guidance for robot $i$.

Rather than reading guidance only from the final Brain layer, we collect the hidden states corresponding to $Q_i$ from a subset of $L$ layers at different depths. Let $h_{i,t}^{(j)}$ denote the query hidden states for robot $i$ at the $j$-th selected layer. We concatenate these states to form its predictive guidance,
\begin{equation}
G_{i,t}
=
\operatorname{Concat}
\left(
h_{i,t}^{(1)},\ldots,h_{i,t}^{(L)}
\right).
\label{eq:brain_guidance}
\end{equation}
The resulting $G_{i,t}$ serves as the interface through which the shared Brain provides robot-specific information to the corresponding action Expert.

\paragraph{Learning Predictive Guidance from Future 3D Features.}
The learnable queries above define where robot-specific guidance is read out, but do not make this guidance predictive. We therefore train their hidden states to predict representations of future collaborative scenes. Given a demonstration at time $t$, let $O_{t+H}$ denote the joint observations $H$ frames later. A frozen 3D foundation model (i.e., VGGT~\citep{wang2025vggt}) jointly processes $O_{t+H}$ and produces a geometry-grounded target representation $F^{\mathrm{tgt}}_{i,t+H}$ for each view $i$.

These future features provide a geometrically informed target for learning the guidance. By jointly reasoning over multiple views to infer 3D scene structure, VGGT captures cross-view geometric relationships. Accordingly, although $F^{\mathrm{tgt}}_{i,t+H}$ corresponds to a particular robot view, it is contextualized by all future views and thus reflects the collaborative scene rather than that view in isolation. Aligning $G_{i,t}$ with this target encourages the Brain to anticipate future robot configurations and changes to shared objects that may depend on the actions of multiple robots.

We use a shared QFormer-style projector $\mathcal{P}$ to map the multi-depth guidance into the target feature space,
\begin{equation}
F^{\mathrm{pred}}_{i,t+H}
=
\mathcal{P}\left(G_{i,t}\right).
\label{eq:future_feature_prediction}
\end{equation}
The Brain is trained by aligning this prediction with the corresponding future 3D features,
\begin{equation}
\mathcal{L}_{\mathrm{align}}
=
\frac{1}{N}
\sum_{i=1}^{N}
\left\|
F^{\mathrm{pred}}_{i,t+H}
-
F^{\mathrm{tgt}}_{i,t+H}
\right\|_F^2.
\label{eq:future_alignment_loss}
\end{equation}
This objective jointly trains the Brain and projector while keeping the visual encoders and 3D foundation model frozen. Future observations are used only as training supervision. At inference time, the Brain produces $G_{i,t}$ solely from the current multi-robot observations $O_t$ and the language instruction $l$.

\subsection{Adapting Local Experts with Brain Guidance}
\label{sec:guidance}

With the Brain learned and frozen, we adapt a pretrained single-robot policy into each robot's Expert by conditioning its action generation on the corresponding predictive guidance. We introduce lightweight residual guidance adapters into the Expert backbone, allowing its intermediate action features to query the Brain guidance while retaining the pretrained policy as initialization.

\paragraph{Adapting Experts with Residual Brain Guidance.}
For robot $i$, let $c_{i,t}=(o_{i,t},s_{i,t},l)$ denote its Expert's conditioning inputs at time $t$. The Expert generates an action chunk $a_{i,t}$ conditioned on $c_{i,t}$ and the corresponding Brain guidance $G_{i,t}$. To incorporate $G_{i,t}$, we attach a residual guidance adapter to each backbone block. As shown at the bottom of Figure~\ref{fig:method}, let $u_{i,b,t}$ denote the intermediate features at block $b$ of robot $i$'s Expert. The adapter uses these features to query the corresponding Brain guidance through cross-attention,
\begin{equation}
A_b(u_{i,b,t},G_{i,t})
=
\operatorname{Linear}_{\mathrm{zero},b}
\left(
\operatorname{CrossAttn}_b
\left(
u_{i,b,t},
G_{i,t},
G_{i,t}
\right)
\right).
\label{eq:guidance_adapter}
\end{equation}
Here, $u_{i,b,t}$ provides the queries, while $G_{i,t}$ provides the keys and values. This allows each backbone block to selectively retrieve predictive scene information from the Brain according to its current intermediate representation. The attended features are then projected to the block's channel dimension through a linear layer whose weights and bias are initialized to zero~\citep{zhang2023adding}. The adapter therefore initially introduces no change to the pretrained Expert, and its output is incorporated through residual addition,
\begin{equation}
\widetilde{u}_{i,b,t}
=
u_{i,b,t}
+
A_b(u_{i,b,t},G_{i,t}).
\label{eq:guidance_residual}
\end{equation}

We adapt each Expert on action demonstrations using the imitation-learning objective of its underlying single-robot policy. Let $\pi_{\theta,i}$ denote robot $i$'s Expert, where $\theta$ comprises its backbone and guidance-adapter parameters. Conditioned on the local inputs $c_{i,t}$ and Brain guidance $G_{i,t}$, the Expert is trained to reproduce the demonstrated action chunk $a_{i,t}$ using
\begin{equation}
\mathcal{L}_{\mathrm{act}}
=
\mathbb{E}_{i,t}
\left[
\ell_{\mathrm{IL}}
\left(
\theta;
c_{i,t},
G_{i,t},
a_{i,t}
\right)
\right],
\label{eq:action_denoising_loss}
\end{equation}
where $\ell_{\mathrm{IL}}$ denotes the imitation-learning objective of the chosen Expert. For example, when the Expert is instantiated as a diffusion policy~\citep{chi2023dp}, $\ell_{\mathrm{IL}}$ corresponds to its standard action-denoising objective. The Brain remains frozen throughout Expert adaptation.

\subsection{Learning Strategy and Inference}
\label{sec:training_inference}

We first train the Brain using $\mathcal{L}_{\mathrm{align}}$. Each Expert is then initialized from a pretrained single-robot policy and augmented with the residual guidance adapters described above. For Expert adaptation, we freeze the Brain and cache its guidance $G_{i,t}$ for the training demonstrations. Using $\mathcal{L}_{\mathrm{act}}$, we first optimize only the guidance adapters while keeping the pretrained backbone frozen, and then jointly fine-tune the adapters and backbone. Each Expert is adapted independently while the shared Brain remains frozen.

At inference time, the Brain processes the current multi-robot observations $O_t$ and language instruction $l$ in a single forward pass, producing predictive guidance $G_{i,t}$ for each robot. Robot $i$'s Expert $\pi_{\theta,i}$ then conditions on its local inputs $c_{i,t}$ and corresponding guidance $G_{i,t}$ to generate an action chunk $a_{i,t}$. The guidance remains fixed during the generation of each action chunk. The robots execute an initial segment of their predicted chunks, observe the updated scene, and repeat the process with new Brain guidance and local inputs. Future observations, the 3D foundation model, and the alignment projector are used only for learning the Brain and are not required at inference time.
\section{Experiments}
\label{sec:experiments}

\subsection{Experimental Setup}
\paragraph{Benchmarks and Metrics.}
We conduct experiments on RoboFactory~\citep{qin2025robofactory} and RoboTwin~2.0~\citep{chen2025robotwin}, two simulation benchmarks for collaborative manipulation. Following the benchmark setting of GauDP and CLS-DP~\citep{wang2026gaudp,park2026distilling}, we evaluate six RoboFactory tasks involving two to four robots that cover tight synchronization, role-asymmetric coordination, and strict sequential dependencies. On RoboTwin~2.0, we evaluate four bimanual tasks under the clean setting, treating each arm as a separate robot~\citep{im2026twinvla}. We measure task success rate over 100 episodes per task unless otherwise stated. For our RoboFactory results in Table~\ref{tab:main}, we report means over three independent training runs, each evaluated on 300 episodes per task, and mean $\pm$ SD for the overall average. We report per-task and average success on each benchmark, with communication payloads and compute latency in Appendix~\ref{sec:latency}.

\begin{table}[t]
  \caption{Success rate comparison across six multi-robot manipulation tasks with two to four robots. \textbf{Bold} highlights the best result in each column.}
  \vspace{2mm}
  \centering
  \small
  \setlength{\tabcolsep}{2.5pt}
  \renewcommand{\arraystretch}{1.12}
  \begin{tabular*}{\linewidth}{@{\extracolsep{\fill}}lrrrrrrr@{}}
    \toprule
    & \multicolumn{3}{c}{2 Robots} & \multicolumn{2}{c}{3 Robots} & 4 Robots & \\
    \cmidrule(r){2-4} \cmidrule(r){5-6} \cmidrule(r){7-7}
    Method & \thead{Lift \\ Barrier} & \thead{Place \\ Food} & \thead{Stack \\ Cube} & \thead{Align \\ Camera} & \thead{Stack \\ Cube} & \thead{Take \\ Photo} & Avg \\
    \midrule
    Centralized-DP (from scratch) & 35\% & 22\% & 18\% & 5\% & 0\% & 10\% & 15.0\% \\
    Decentralized-DP (from scratch) & 70\% & 32\% & 20\% & 12\% & 40\% & 28\% & 33.7\% \\
    2D Dense Policy & 3\% & 2\% & 0\% & 0\% & 0\% & 9\% &   2.3\%\\
    DP3 (XYZ) & 30\% & 21\% & 1\% & 3\% & 0\% & 9\% &  10.7\% \\
    DP3 (XYZ+RGB) & 31\% & 25\% & 1\% & 18\% & 0\% & 11\% & 14.3\%\\
    3D Dense Policy & 28\% & 18\% & 0\% & 0\% & 0\% & 7\% &   8.8\%\\
    GauDP & 72\% & 15\% & 2\% & 26\% & 0\% & 3\% & 19.7\%\\
    CLS-DP & 61\% & 43\% & 39\% & 55\% & 20\% & 8\% & 37.7\%\\
    \midrule
    \textbf{Ours}
    & \textbf{97.0\%} & \textbf{81.3\%} & \textbf{80.8\%}
    & \textbf{97.4\%} & \textbf{85.4\%} & \textbf{78.6\%} & \textbf{86.8\% $\pm$ 3.0\%} \\
    \bottomrule
  \end{tabular*}
  \label{tab:main}
\end{table}

\paragraph{Baselines.}
We compare our method with image-based and point-cloud-based policies under centralized and decentralized execution. The image-based baselines include Centralized-DP and Decentralized-DP, both adapted from Diffusion Policy~\citep{chi2023dp}, 2D Dense Policy~\citep{su2025dense}, centralized GauDP~\citep{wang2026gaudp}, and decentralized CLS-DP~\citep{park2026distilling}. The point-cloud-based baselines include DP3 with XYZ or XYZ+RGB inputs~\citep{ze2024dp3} and 3D Dense Policy~\citep{su2025dense}. We train Centralized-DP and Decentralized-DP from scratch. For the other baselines, we use published RoboFactory results from GauDP~\citep{wang2026gaudp} and CLS-DP~\citep{park2026distilling}.

\paragraph{Implementation Details.}\begin{figure}[t]
  \centering
  \includegraphics[width=\textwidth]{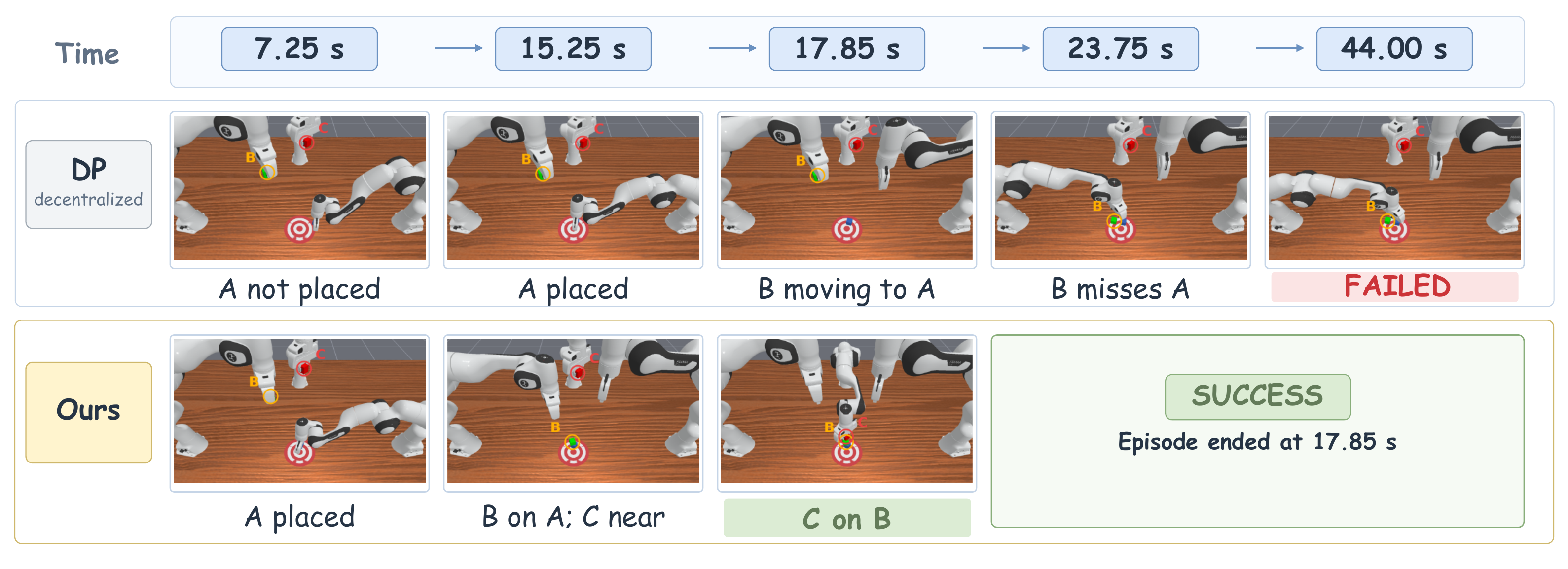}
  \caption{\textbf{Qualitative comparison on Three Robots Stack Cube.} The robots must place cube A on the target, stack B on A, and stack C on B. Each column shows both rollouts at the same elapsed time. Our method (bottom) completes the three placements, whereas Decentralized-DP (top) misses A when placing B and fails with C still held.}
  \label{fig:qualitative_stack}
\end{figure}

Our implementation uses a Qwen2.5-0.5B Brain with frozen DINOv2 and SigLIP visual encoders, while each action Expert uses a ResNet-18 encoder and a 1D U-Net. All images are resized to $224\times224$. We align hidden states from Brain blocks 8, 13, 18, and 23 with teacher features extracted from the future observation at $t+H$, where $H=8$. When $t+H$ exceeds the end of an episode, we use the final available observation as the future target. For the alignment loss, we normalize each view's error by its target token count, average over valid views within each sample, and then average across the batch. For each benchmark, we train a single shared Brain jointly across the evaluated tasks for 50 epochs before freezing it. The shared projector uses two self-attention layers followed by a linear projection to map the concatenated Brain states to the teacher feature space. We pretrain the single-robot action model for 200 epochs on three single-robot tasks, train only the guidance adapters for 50 epochs, and then fine-tune each Expert together with its adapters for 150 epochs. All training stages use a learning rate of $10^{-4}$ and a batch size of 256. At inference, each Expert conditions on two observation steps, predicts a 16-step action chunk, and executes eight action steps before replanning. We use VGGT~\citep{wang2025vggt} as the frozen 3D teacher for future feature supervision by default and evaluate Depth Anything 3 (DA3)~\citep{lin2025depth} as an alternative teacher in Section~\ref{sec:ablation}.

\subsection{Quantitative Results}
\label{sec:quantitative}

\begin{wrapfigure}{r}{0.42\linewidth}
  \centering
  \vspace{-5mm}
  \includegraphics[width=\dimexpr\linewidth-3mm\relax]{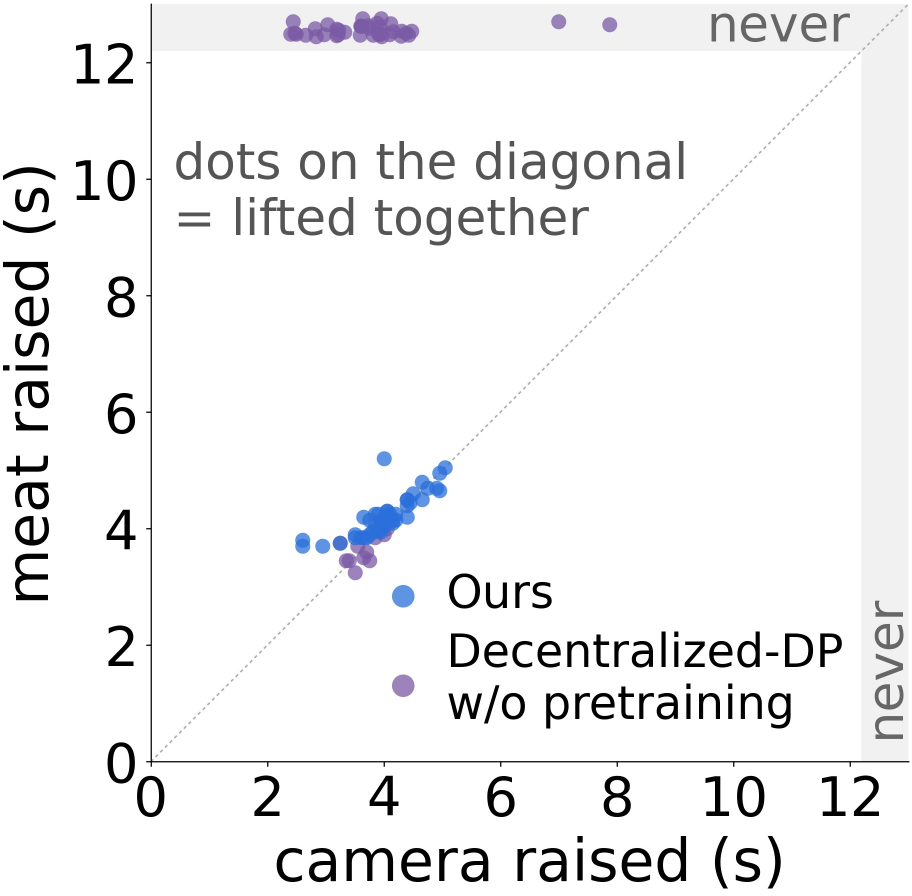}
  \vspace{-3mm}
  \caption{Camera Alignment lift timing.}
  \label{fig:lift_timing}
  \vspace{-5mm}
\end{wrapfigure} 

\paragraph{Multi-Robot Manipulation on RoboFactory.}
As shown in Table~\ref{tab:main}, our method outperforms the published baselines on all six tasks, with an average of $86.8\% \pm 3.0\%$.
It outperforms the best-performing decentralized baseline, CLS-DP, and centralized baseline, GauDP, by 49.1 and 67.1 percentage points in average success rate, respectively.
The gains are most pronounced on tasks in which robots build on the outcomes of their teammates' earlier steps. On Three Robots Stack Cube and Take Photo, our method reaches 85.4\% and 78.6\%, whereas the best published baselines reach 20\% and 11\%, respectively.
These results demonstrate consistent improvements across teams of two to four robots and different coordination structures, with particularly large gains on tasks involving strict sequential dependencies.

\begin{table}[t]
  \caption{Success rate comparison across four bimanual manipulation tasks on RoboTwin 2.0 (100 episodes per task). \textbf{Bold} highlights the best result in each column.}
  \vspace{2mm}
  \centering
  \small
  \setlength{\tabcolsep}{4pt}
  \renewcommand{\arraystretch}{1.12}
  \begin{tabular*}{\linewidth}{@{\extracolsep{\fill}}lrrrrr@{}}
    \toprule
    Method & \makecell{Handover\\Block} & \makecell{Put Object\\Cabinet} & \makecell{Place Dual\\Shoes} & Lift Pot & Avg. \\
    \midrule
    Decentralized-DP & 42\% & 46\% & 38\% & 94\% & 55.0\% \\
    GauDP~\citep{wang2026gaudp} & 52\% & 40\% & 24\% & 96\% & 53.0\% \\
    \midrule
    \textbf{Ours} & \textbf{77\%} & \textbf{62\%} & \textbf{56\%} & \textbf{99\%} & \textbf{73.5\%} \\
    \bottomrule
  \end{tabular*}
  \label{tab:robotwin}
\end{table}

\paragraph{Bimanual Manipulation on RoboTwin 2.0.}
To test whether our framework generalizes beyond RoboFactory, we compare our method with a pretrained Decentralized-DP control and GauDP~\citep{wang2026gaudp} on RoboTwin~2.0~\citep{chen2025robotwin}. All three methods use the same demonstrations and evaluation seeds. As shown in Table~\ref{tab:robotwin}, our method reaches 73.5\% average success, outperforming both Decentralized-DP (55.0\%, +18.5 points) and GauDP (53.0\%, +20.5 points) across all four tasks.

\subsection{Qualitative Comparison}
\label{sec:qualitative}

We examine the coordination behavior on Three Robots Stack Cube (Figure~\ref{fig:qualitative_stack}), where the robots must place cube A on the target, stack B on A, and then stack C on B. Our method completes the three placements in sequence, whereas Decentralized-DP misses A when placing B, leaving the robot holding C unable to proceed. This example highlights the benefit of shared predictive context. By observing all robots' views and learning from geometry-grounded future scene features, the Brain provides each Expert with scene information beyond its local observation. Each Decentralized-DP policy instead acts without such shared predictive guidance.

We also examine temporal coordination on Camera Alignment, where two robots raise the camera while the third raises the object to align with it (Figure~\ref{fig:lift_timing}). With Brain guidance, the third robot raises the object at nearly the same time as the camera.

\subsection{Ablation Study}
\label{sec:ablation}

\begin{table}[t]
    \centering
    \caption{Ablation study and pretrained policy controls across six RoboFactory tasks (success rates in \%). Ours uses VGGT as the 3D teacher. Entries with $\pm$ report mean and SD over three independent training runs (300 episodes per task each); all other rows are evaluated over 100 episodes per task.}
    \label{tab:ablation}

    \small
    \setlength{\tabcolsep}{2pt}
    \renewcommand{\arraystretch}{1.15}

    \begin{tabular*}{\linewidth}{
        @{\extracolsep{\fill}} l *{7}{c} @{}
    }
        \toprule
        & \multicolumn{3}{c}{2 Robots}
        & \multicolumn{2}{c}{3 Robots}
        & 4 Robots
        & \\
        \cmidrule(lr){2-4}
        \cmidrule(lr){5-6}
        \cmidrule(lr){7-7}

        Variant
        & \makecell{Lift \\ Barrier}
        & \makecell{Place \\ Food}
        & \makecell{Stack \\ Cube}
        & \makecell{Align \\ Camera}
        & \makecell{Stack \\ Cube}
        & \makecell{Take \\ Photo}
        & Avg.\ $\uparrow$ \\
        \midrule

        \textbf{Ours}
        & 97.0 & 81.3 & 80.8 & 97.4 & 85.4 & 78.6 & \textbf{86.8$\pm$3.0} \\

        \midrule
        w/o future-alignment (H=0)
        & 96 & 83 & 10 & 99 & 53 & 67 & 68.0 \\
        w/o alignment (joint training)
        & 59 & 0 & 0 & 0 & 0 & 0 & 9.8 \\
        w/o alignment (frozen VLM)
        & 98.6 & 81.1 & 6.8 & 98.4 & 68.4 & 83.6 & 72.8$\pm$0.8 \\
        w/o multi-view input
        & 97 & 82 & 73 & 95 & 78 & 60 & 80.8 \\
        w/o multi-depth
        & 95 & 76 & 74 & 92 & 80 & 70 & 81.2 \\

        \midrule
        Alignment w/ DA3~\citep{lin2025depth}
        & 96 & 78 & 49 & 94 & 61 & 81 & 76.5 \\
        Alignment w/ DINOv2~\citep{oquab2023dinov2}
        & 98 & 82 & 79 & 98 & 67 & 79 & 83.8 \\

        \midrule
        Centralized-DP w/ pretraining
        & 56.4 & 60.2 & 5.1 & 90.3 & 11.7 & 33.9 & 42.9$\pm$1.0 \\
        Decentralized-DP w/ pretraining
        & 78.4 & 82.2 & 7.3 & 86.2 & 43.9 & 73.8 & 62.0$\pm$0.8 \\
        \bottomrule
    \end{tabular*}
\end{table}

\begin{figure*}[t]
  \centering
  \includegraphics[width=\textwidth]{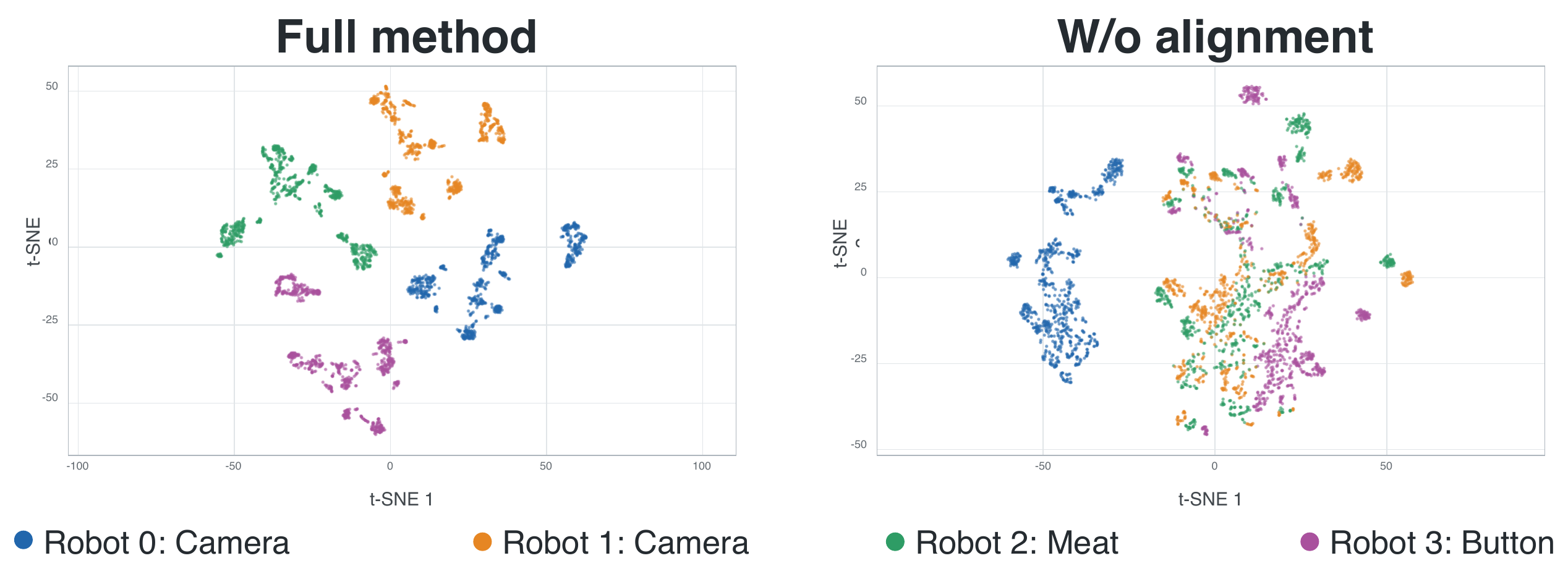}
  \caption{\textbf{t-SNE of Brain guidance on Take Photo.} Each point is the Brain guidance that one robot receives when predicting one action chunk. Robots 0 and 1 (blue and orange) handle the camera, and Robots 2 and 3 (green and purple) handle the meat and the button, respectively. With future 3D feature alignment (left), the guidance for each robot forms separate clusters. The right panel shows w/o alignment (joint training), whose guidance for Robots 1--3 is mixed. This variant differs from w/o alignment (frozen VLM) in Table~\ref{tab:ablation}.}
  \label{fig:tsne}
\end{figure*}

We ablate the design of the Brain on all six tasks (Table~\ref{tab:ablation}). The table combines design ablations with additional pretrained policy controls. The full model uses VGGT~\citep{wang2025vggt} as the 3D teacher.

\paragraph{Future 3D Feature Alignment.}
Predicting future 3D scene features is more effective than aligning with the current scene. Setting $H=0$ retains 3D feature alignment but uses current observations as targets and achieves 68.0\% average success (Table~\ref{tab:ablation}). The largest drops occur on the two Stack Cube tasks, where later placements depend on the outcomes of teammates' earlier actions. Future alignment encourages the Brain to anticipate these collaborative scene changes. We further examine the role of alignment through two variants. The w/o alignment (frozen VLM) variant retains the same two-stage pipeline and Expert adaptation but keeps the Brain at its pretrained VLM weights, reducing average success from 86.8\% to 72.8\%. The w/o alignment (joint training) variant instead trains the Brain and Experts together using only the action loss and achieves 9.8\%. On Take Photo, this jointly trained Brain produces mixed guidance for Robots 1--3, whereas the full model yields separate clusters for each robot, including the two handling the same camera (Figure~\ref{fig:tsne}). The w/o multi-depth variant uses only the final Brain block (block 23) for both alignment and guidance and achieves 81.2\% average success.

\paragraph{Multi-View versus Single-View Brain Inputs.}
In the local variant, we feed each robot's view to the Brain separately and keep the alignment target unchanged. The 3D teacher still processes all robots' future views jointly during training, so this variant retains multi-view target supervision while restricting the Brain's current inputs to a local view. This variant achieves 80.8\% average success and 60\% on the four-robot Take Photo task. With only its own view, the Brain must anticipate changes caused by teammates and objects that may not be directly visible, whereas the shared Brain can observe them through the other robots' views.

\paragraph{Choice of Alignment Teacher.}
Replacing VGGT with Depth Anything 3 (DA3)~\citep{lin2025depth} as the 3D teacher yields 76.5\% average success, outperforming the best-performing published baseline on every task. DA3 reaches 49\% and 61\% on the two Stack Cube tasks and 81\% on Take Photo. Replacing VGGT with future DINOv2 features extracted independently from each view yields 83.8\% average success. DINOv2's frozen features support both semantic segmentation and monocular depth estimation~\citep{oquab2023dinov2,el2024probing}, capturing object semantics alongside spatial structure. These complementary cues may provide informative future targets for anticipating changes in objects and robot configurations, helping explain its strong performance. This variant retains the Brain's access to all robots' current views and its future-feature prediction objective. Together with the alignment controls, this result supports our central design of learning a shared predictive Brain to anticipate collaborative scene outcomes and guide individual Experts.

\paragraph{Pretrained Policy Controls.}
To separate the effect of single-robot pretraining from Brain guidance, we initialize both Centralized-DP and Decentralized-DP from the same pretrained single-robot policy (Table~\ref{tab:ablation}). Pretraining substantially improves both baselines over training from scratch, raising Centralized-DP to 42.9\% and Decentralized-DP to 62.0\% on average, yet both remain well below our 86.8\% and struggle on the sequential Stack Cube tasks. These controls confirm that the primary gain comes from shared predictive Brain guidance rather than single-robot pretraining alone.

\subsection{Localized Expert Upgrade}
\label{sec:expert_upgrade}

\begin{figure*}[t]
  \centering
  \includegraphics[width=\textwidth]{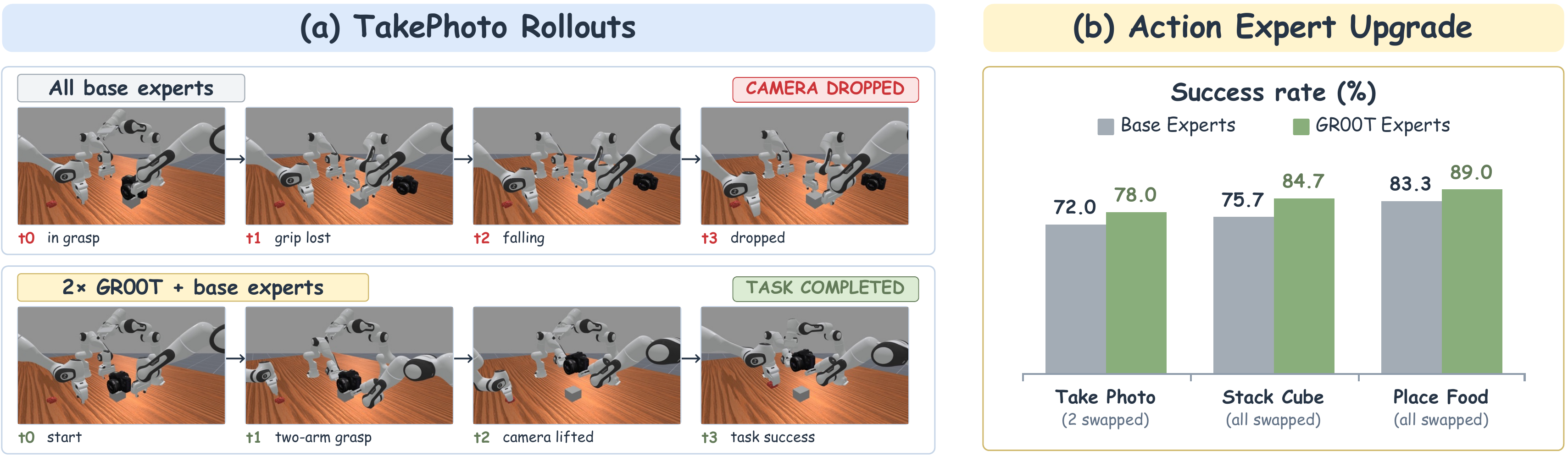}
  \caption{\textbf{Action expert upgrade with a frozen Brain.} (a) A common failure pattern in Take Photo, in which the camera slips from the gripper after being grasped and falls to the table (top). Replacing only the action experts of the two camera-handling robots with GR00T yields a two-arm grasp that lifts the camera, and the team completes the task (bottom). (b) Replacing selected or all action experts with GR00T N1.7 while keeping the shared Brain frozen consistently improves success rates across all three tasks.}
  \label{fig:expert_upgrade}
\end{figure*}

Because each robot has its own Action Expert, an individual action model can be upgraded without retraining the Brain or the other Experts. We first examine a localized upgrade on Take Photo, where a common failure pattern is that the camera slips from the gripper after being grasped and falls to the table (Figure~\ref{fig:expert_upgrade}(a)). Since this failure arises in the two robots handling the camera, we replace only their Action Experts with GR00T N1.7~\citep{bjorck2025gr00t}, a pretrained vision-language-action model, keeping its vision-language backbone frozen and fine-tuning only its action head with guidance adapters. Unlike the three-run averages in Table~\ref{tab:main}, each upgrade experiment conducts a paired comparison from a single trained base team. Specifically, we keep one shared Brain checkpoint frozen across tasks, hold all unreplaced Experts fixed, train each replacement configuration once, and evaluate the base and upgraded teams on identical evaluation seeds over 100 episodes on Take Photo and 300 episodes each on Two Robots Stack Cube and Place Food. Under this paired protocol, replacing only the two camera-handling Experts on Take Photo raises the success rate from 72\% to 78\%, while the Brain and the other two Experts remain unchanged (Figure~\ref{fig:expert_upgrade}(b)). Extending this GR00T N1.7 replacement to all Experts in Two Robots Stack Cube and Place Food similarly improves success from 75.7\% to 84.7\% and from 83.3\% to 89.0\%, respectively. These results demonstrate that a single frozen Brain can guide action models with a different architecture, supporting both selective and full-team upgrades without modifying the Brain or unreplaced controllers.

\section{Conclusion}
\label{sec:conclusion}

In this paper, we presented a multi-robot manipulation framework that separates team-level coordination from robot-specific action generation through a shared predictive Brain and individual Action Experts. The Brain integrates observations across robots and learns to anticipate collaborative scene outcomes through multi-depth alignment with future 3D features, producing robot-specific predictive guidance for each Expert. Each Expert then combines its guidance with local observations to generate actions, preserving the modularity of pretrained single-robot policies while enabling coordination through a shared understanding of the future scene. Experiments on RoboFactory and bimanual tasks in RoboTwin~2.0 demonstrate improved collaborative manipulation performance over decentralized and centralized baselines, while allowing individual Experts to be replaced or adapted without retraining the Brain or other controllers. These results demonstrate the effectiveness of combining shared predictive representations with independently adaptable controllers for multi-robot manipulation.

\subsection*{AI use statement}

Codex assisted with code implementation. The authors manually reviewed the
AI-assisted code and used AI tools for an additional cross-check. ChatGPT
helped edit the manuscript's language and assess its presentation. AI tools
also surfaced potentially overlooked related work, which the authors
evaluated while conducting the literature search and selecting citations.
The authors supervised training, reviewed each paragraph of the manuscript,
and made the final research and editorial decisions. They are responsible
for the manuscript's content and claims, as well as any artifacts developed
with AI assistance.

\bibliography{iclr2027_conference}
\bibliographystyle{iclr2027_conference}

\appendix
\newpage
\section{Supplementary Material}
\label{sec:supp}

\subsection{Task Descriptions}
\label{sec:supp_tasks}
We evaluate on six collaborative tasks from RoboFactory, summarized in Table~\ref{tab:supp_tasks}. Each robot is a single arm with a 9-dimensional proprioceptive state and an 8-dimensional action. All robots in a task receive the same one-sentence instruction, such as ``Two robots collaboratively lift a barrier.'' An episode counts as a success if the condition listed for its task is satisfied before the step limit is reached. Training uses the demonstrations provided by the benchmark, with 150 demonstrations for each task.

\begin{table}[ht]
    \centering
    \caption{\textbf{RoboFactory tasks used in our evaluation.}}
    \label{tab:supp_tasks}
    \footnotesize
    \setlength{\tabcolsep}{4pt}
    \renewcommand{\arraystretch}{1.2}
    \begin{tabular}{@{}>{\raggedright\arraybackslash}p{0.15\linewidth} c >{\raggedright\arraybackslash}p{0.37\linewidth} >{\raggedright\arraybackslash}p{0.33\linewidth}@{}}
        \toprule
        Task & Robots & Robot roles & Success condition \\
        \midrule
        Lift Barrier & 2
        & Both robots grasp opposite ends of a long barrier and raise it together.
        & The barrier reaches the target height and stays stable. \\
        Place Food & 2
        & One robot removes the lid of a pot, and the other puts the food into the pot.
        & The food lies inside the pot, within a distance threshold of the pot center. \\
        Two Robots Stack Cube & 2
        & One robot moves the blue cube to a target position, and the other stacks the green cube on it.
        & The blue cube is at the target position, and the green cube rests on top of it. \\
        Camera Alignment & 3
        & Two robots hold a camera from both sides and raise it, while the third places an object at a target position aligned with the camera.
        & The camera reaches the target height, and the object is at its aligned position. \\
        Three Robots Stack Cube & 3
        & The robots place the blue, green, and red cubes in turn to build a stack at a target position.
        & The blue cube is at the target position, with the green cube on it and the red cube on top. \\
        Take Photo & 4
        & Three robots align the camera and the object as in Camera Alignment, and the fourth presses the shutter.
        & The Camera Alignment condition holds, and the fourth end effector is within a threshold of the shutter. \\
        \bottomrule
    \end{tabular}
\end{table}

\subsection{Additional Implementation Details}
\label{sec:supp_impl}
This section complements the implementation details in the main paper. Table~\ref{tab:supp_hparams} lists the configuration of each training stage.

\begin{table}[ht]
    \centering
    \caption{\textbf{Training and inference configuration.} Expert epochs are listed for single-robot pretraining, adapter-only training, and joint fine-tuning, respectively.}
    \label{tab:supp_hparams}
    \footnotesize
    \setlength{\tabcolsep}{6pt}
    \renewcommand{\arraystretch}{1.15}
    \begin{tabular}{@{}l l l@{}}
        \toprule
        Setting & Brain (Stage 1) & Action Experts \\
        \midrule
        Optimizer & AdamW & AdamW \\
        Learning rate & $10^{-4}$ & $10^{-4}$ \\
        Weight decay & $0.01$ & $10^{-6}$ \\
        Batch size & 256 & 256 \\
        Epochs & 50 & 200 / 50 / 150 \\
        Precision & bfloat16 & float32 \\
        \midrule
        Selected Brain blocks & 8, 13, 18, 23 & -- \\
        Latent tokens per view & 4 & -- \\
        Future offset $H$ & 8 frames & -- \\
        Target features & VGGT final block, $261\times2048$ per view & -- \\
        \midrule
        Diffusion steps (train / inference) & -- & 100 / 100 \\
        Observation steps & -- & 2 \\
        Predicted / executed action steps & -- & 16 / 8 \\
        \bottomrule
    \end{tabular}
\end{table}

\paragraph{Brain.}
The Brain is initialized from a Prismatic VLM checkpoint that combines Qwen2.5-0.5B, with 24 blocks and hidden size 896, and DINOv2 and SigLIP visual encoders. The visual encoders remain frozen, and the Brain has 385M trainable parameters. Each image is resized directly to $224\times224$ without cropping, following the preprocessing of the pretrained checkpoint. Because the number of visual tokens is fixed within a forward pass, each training batch contains samples with the same number of views. The shared projector $\mathcal{P}$ is implemented as a QFormer-style module with two self-attention layers, eight attention heads, and hidden width 896, followed by a linear projection to the VGGT feature dimension. The future offset $H=8$ corresponds to 0.4\,s at the 20\,Hz control rate. We train the Brain on four GPUs with 10 warmup steps and gradient-norm clipping at 1.0.

\paragraph{Action expert.}
Each expert follows Diffusion Policy. A ResNet-18 with group normalization encodes each RGB frame into a 128-dimensional feature. A frozen SigLIP~2 text encoder embeds the instruction, which is then projected to 128 dimensions. The image features and proprioceptive states from the two most recent steps, together with the instruction embedding, form a 402-dimensional condition that enters the 1D U-Net through FiLM. The expert predicts the added noise under a squared-cosine noise schedule. Every block of the U-Net has its own guidance adapter, which attends to the concatenated Brain states from all selected blocks. Each adapter uses 4-head attention with width 128. The adapters add 3.65M parameters to the 80.1M parameters of the pretrained policy.

\paragraph{Training and inference.}
The single-robot policy is pretrained on the single-robot tasks of RoboFactory. These tasks share the proprioceptive and action spaces of the multi-robot tasks and contain no multi-robot demonstrations. The six evaluation tasks involve 16 robots in total, and each robot receives its own expert initialized from this policy. For Stage 2, we compute the guidance of the frozen Brain once and cache it. The optimizer state and the exponential moving average (EMA) of the expert weights carry over from adapter-only training to joint fine-tuning, and we evaluate the EMA weights.

\subsection{Communication and Compute Latency}
\label{sec:latency}

\begin{table}[t]
  \caption{Compute latency per four-robot replanning update on Take Photo on one NVIDIA H200 GPU. Values are medians over 50 updates after five warm-up updates. Total is measured over the full pipeline rather than obtained by summing component medians. GauDP~\citep{wang2026gaudp} uses its released architecture with random weights; CLS-DP~\citep{park2026distilling} uses an approximate reconstruction with random weights. The action horizons are 16 for ours and 8 for GauDP and CLS-DP. Success rates are from Table~\ref{tab:main}.}
  \vspace{2mm}
  \centering
  \small
  \setlength{\tabcolsep}{2.5pt}
  \renewcommand{\arraystretch}{1.12}
  \begin{tabular*}{\linewidth}{@{\extracolsep{\fill}}lrrrrr@{}}
    \toprule
    Method & \makecell{Shared Brain\\(ms)} & \makecell{Local Brain\\(ms)} & \makecell{Action generation\\(ms)} & \makecell{Total\\(ms)} & \makecell{Avg.\ success\\(\%)} \\
    \midrule
    CLS-DP & --- & 24.08 & 463.47 & 487.84 & 37.7\% \\
    GauDP & 425.03 & --- & 423.17 & 848.26 & 19.7\% \\
    \midrule
    \textbf{Ours} & \textbf{72.37} & --- & 526.52 & 599.15 & \textbf{86.8\%} \\
    \bottomrule
  \end{tabular*}
  \label{tab:latency}
\end{table}

At inference time, the Brain runs once per replanning update (every eight control steps) on the robots' current RGB images only, while each robot keeps its observation history, proprioception, and action generation local and reuses the same guidance throughout denoising. On the four-robot Take Photo task, the four robots upload 900\,KB of uncompressed RGB images and receive 224\,KB of FP32 guidance in total per update, where 1\,KB denotes 1,024 bytes. Each uploaded image is $320\times240$ RGB before resizing to $224\times224$ for the Brain, and each returned guidance tensor contains $4\times4\times896$ FP32 values. As shown in Table~\ref{tab:latency}, on a single NVIDIA H200 GPU, the shared Brain accounts for 72.37\,ms (12\%) of the 599.15\,ms total compute latency per replanning update. With comparable latency to CLS-DP~\citep{park2026distilling} (599.15 vs.\ 487.84\,ms) and lower latency than GauDP~\citep{wang2026gaudp} (848.26\,ms), our method achieves substantially higher task success. Moreover, because each robot runs its own Expert locally, it can reuse the most recent guidance if a Brain update is delayed, whereas a centralized joint policy halts all robots if its single model fails.

\section{Additional Qualitative Results}
\label{sec:supp_qual}

\begin{figure}[t]
  \centering
  \includegraphics[width=\textwidth]{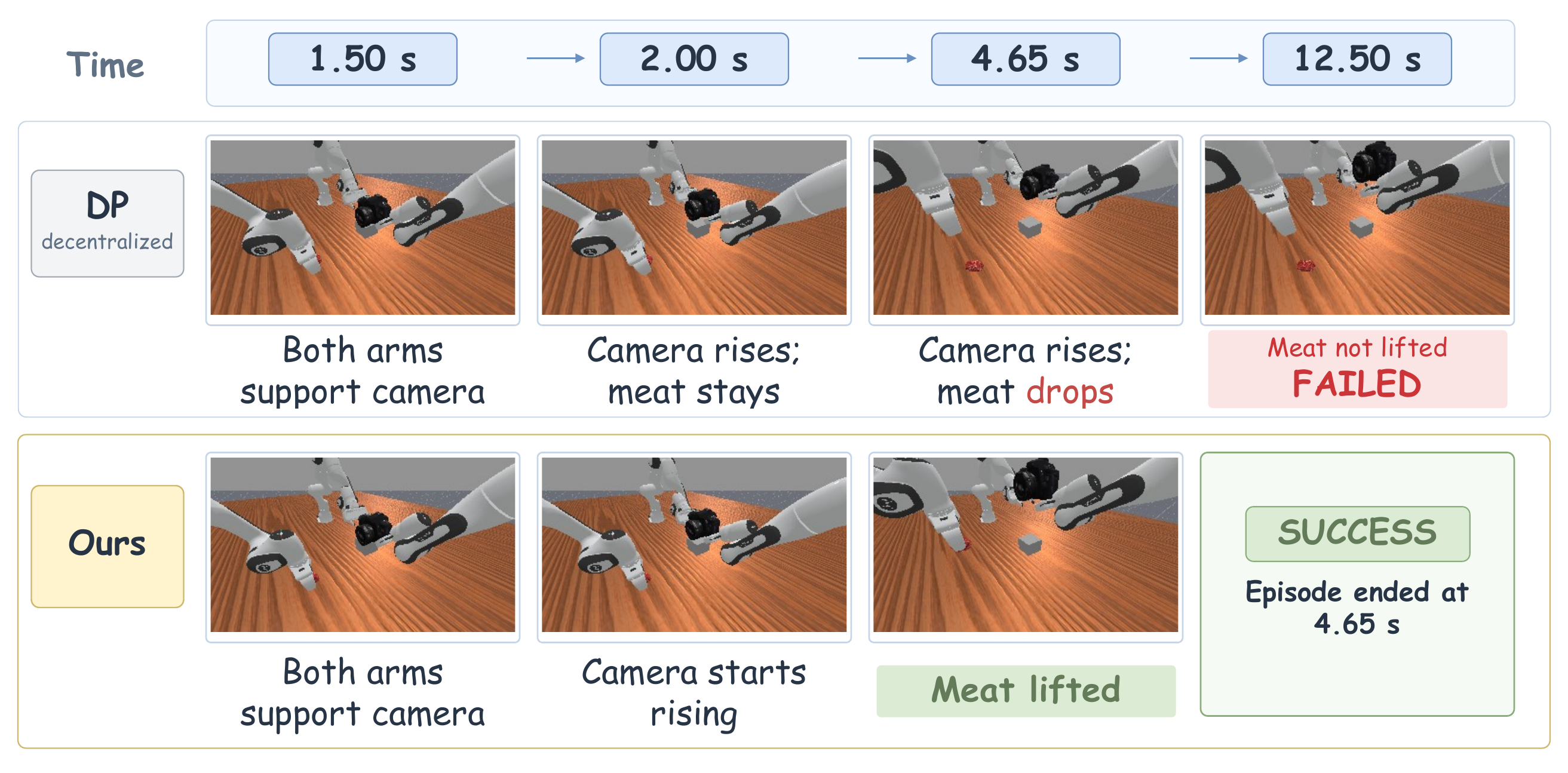}
  \caption{\textbf{Qualitative comparison on Camera Alignment.} Two robots must raise the camera while the third lifts the object into alignment with it. Each column shows both rollouts at the same elapsed time. Our method (bottom) lifts the object together with the camera, whereas Decentralized-DP (top) fails to lift the object.}
  \label{fig:qualitative_camera}
\end{figure}

We qualitatively compare our method with Decentralized-DP on Camera Alignment (Figure~\ref{fig:qualitative_camera}), where two robots raise the camera while the third lifts the object into alignment with it. Our method lifts the object together with the camera, whereas Decentralized-DP raises the camera but fails to lift the object. This rollout is consistent with the lift-timing pattern in Figure~\ref{fig:lift_timing}. We attribute this difference to the shared Brain. It observes all robots' views and is trained to anticipate the future scene, in which the object rises together with the camera. Its guidance therefore conveys the camera's progress to the third robot, which cannot infer it reliably from its own view. Each Decentralized-DP policy instead acts without a representation shared with its teammates.

\section{Limitations}
\label{sec:supp_limitations}
Because the Shared Predictive Brain is trained solely through alignment with features from a frozen 3D foundation model, our method inherits the limitations of this teacher. Inaccuracies in the teacher features, such as imprecise geometry when objects are heavily occluded by robot arms or observed from few overlapping views, become part of the alignment targets, and the resulting guidance may misrepresent spatial relationships between robots and shared objects. Each action expert still receives its own observation, proprioceptive state, and instruction, which may partially compensate for inaccurate guidance. Since the teacher is used only during Brain training, it can be replaced by a stronger 3D foundation model without changing the architecture or the inference procedure.

\section{Broader Impacts}
\label{sec:supp_impacts}
This work aims to enable robot teams to coordinate on manipulation tasks that a single robot cannot complete alone, which may benefit applications such as manufacturing, logistics, and household assistance. Because our method reuses a policy pretrained on single-robot tasks, it may also reduce the cost of collecting multi-robot demonstrations. However, inaccurate guidance or poorly synchronized actions could cause collisions or dropped objects when deployed on physical robots near people, so real-world use would require safety constraints, collision monitoring, and human oversight beyond the simulated evaluation in this paper.

\end{document}